\documentclass[11pt]{article}

\usepackage[margin=1in]{geometry}
\usepackage{graphicx}
\usepackage{booktabs}
\usepackage{indentfirst}
\usepackage{amsmath,amssymb}
\usepackage{xurl}
\usepackage{caption}
\usepackage{algorithm}
\usepackage{algpseudocode}
\usepackage[colorlinks=true,urlcolor=blue,citecolor=blue,linkcolor=blue]{hyperref}
\usepackage[T1]{fontenc}
\usepackage{microtype}

\title{SATO: A Scheduling Harness for Turning SOPs into Single-Worker Work Orders}

\author{
  Yanfei Zhang\textsuperscript{1,\textdagger}, Tong Zhu\textsuperscript{2,\textdagger}, Changhui Lv\textsuperscript{1}, Zehua Lu\textsuperscript{1},\\
  Jiaqi Shen\textsuperscript{1,*}, Yuming Lu\textsuperscript{1,2,*} and Ze-Hua Guo\textsuperscript{1,*}\\[4pt]
  \small
  \textsuperscript{1}School of Agriculture and Biology, Shanghai Jiao Tong University, Shanghai, China\\[2pt]
  \textsuperscript{2}College of Life Sciences, South China Agricultural University, Guangzhou, China\\[4pt]
  \small
  \textsuperscript{\textdagger}Yanfei Zhang and Tong Zhu contributed equally to this work.\\[2pt]
  \textsuperscript{*}Correspondence may be addressed to Jiaqi Shen (shenjiaqi@sjtu.edu.cn),\\
  Yuming Lu (luymin@sjtu.edu.cn) or Ze-Hua Guo (sjtu15364534609@sjtu.edu.cn).\\[2pt]
  \small
  Yanfei Zhang (2021zx@sjtu.edu.cn), Tong Zhu (zhutong1@stu.scau.edu.cn),\\
  Changhui Lv (l2490192033@sjtu.edu.cn), Zehua Lu (1124lu@sjtu.edu.cn)
}
\date{}

\begin{document}

\maketitle

\begin{abstract}
Standard operating procedures (SOPs) describe individual processes, but assigning work across batches requires decisions about when a worker can switch tasks and where each batch can safely pause. In this work, we developed \underline{S}OPs through \underline{A}I \underline{T}o \underline{O}rders (SATO), a scheduling harness for general-purpose large language models that assigns one worker's setup phase across batches. From reviewed SOP nodes and requested batch counts, the harness identifies shift options that preserve a feasible continuation, then translates model selections into batch-specific work orders. Using solid-state fermentation setup as an example, we scheduled eleven batches comprising 241 node instances and 37~h~40~min of hands-on labor. Under an eight-hour shift limit, an approved overnight pause reduced the schedule from six shifts to five. Finishing before the weekend also shortened the window over which setup electricity is attributed, re-distributing the same continuous load across time-of-use bands and lowering attributed electricity cost by 39.0--39.8\% across four city tariff scenarios. We present this as a demand-side time-of-use allocation rather than a measured energy saving: the percentage is independent of the assumed load composition and prices where the setup's load falls, not whether that load is reduced. With a nine-hour shift limit, DeepSeek in standard and reasoning modes and Qwen each allocated the same workload across five shifts. The published harness reproduces each recorded schedule and its Gantt chart offline from the reviewed node registry and five model selections.
\end{abstract}

\section{Introduction}

Standard operating procedures (SOPs) encode the actions, materials and conditions required to carry out a process. Turning these instructions into daily work orders also requires decisions about task boundaries, resource availability, permissible interruptions and material handovers. When several workflows share operators and equipment, planners must coordinate these requirements across batches while preserving the sequence and provenance of each operation. A workflow graph can make these decisions explicit by linking each task to its source instruction, materials and scheduling constraints.

Resource-constrained project scheduling provides a framework for activities linked by precedence and competing for limited resources~\cite{hartmann2010}. Applying this framework to prose SOPs requires planners to record active labor, equipment occupancy, process-dependent timing and allowable pause points. Industrial work-order research offers two useful points of comparison. Sexton et al.~\cite{sexton2018} benchmark keyword extraction from maintenance work orders, and Navinchandran et al.~\cite{navinchandran2022} connect concepts in maintenance records to operational indicators. Both take existing work orders as input. In the present prototype the work order is an output, assembled prospectively from a schedule. Funk et al.~\cite{funk2017} study how workers receive and use in-situ assembly instructions. Our evaluation concerns how instructions are assigned to shifts and linked back to their SOP and material inputs.

Process extraction from prose predates LLMs. Friedrich et al.~\cite{friedrich2011} generate process models from natural-language descriptions, and PET supplies annotated activities, actors, gateways and flows for evaluating extraction~\cite{bellan2022}. Kourani et al.~\cite{kourani2024} use LLMs to generate process models and handle invalid outputs. In the laboratory domain, LabOP already supports executable protocol representations, provenance and human-readable protocols~\cite{bartley2023}. The LabCompiler preprint also describes translation of imperfect protocols into coordinated human and machine workflows~\cite{li2026}. These precedents cover much of the representation and extraction pipeline.

SATO shares representation goals with these precedents but targets a different decision. LabOP~\cite{bartley2023} specifies executable protocols with provenance and human-readable rendering, and LabCompiler~\cite{li2026} compiles imperfect protocols into coordinated human and machine workflows; neither assigns one worker's setup phase to shifts and batches under an elapsed-shift limit, and neither records per-shift model selections for offline replay. SATO's harness adds three capabilities in addition to the reviewed node registry: (i) a feasibility-checked menu of shift patterns, (ii) recorded, replayable model selections, and (iii) batch-specific work orders and collection clocks. The representation and extraction steps are deliberately reused from the precedents rather than re-implemented, and the harness is evaluated on scheduling rather than extraction accuracy.

The remaining challenge is to connect extracted process structure to cross-workflow allocation and operator-facing instructions while preserving task provenance and material dependencies. In this work, we developed a workflow named \underline{S}OPs through \underline{A}I \underline{T}o \underline{O}rders (SATO), linking SOP text, reviewed function units, typed workflow graphs, single-worker setup schedules and daily work orders. The workflow graph links each node to its source instruction. When that node is scheduled, its work order records the batch run and the individual task assignment. Version records identify changes to workflow units. Domain-specific objects, actions, resources and process rules enter through a node library and structured workflow data. Solid-state fermentation (SSF) serves as an application example for evaluating workflow composition and model-assisted scheduling~\cite{guo2026}. Its manual operations, equipment cycles and timed observations exercise the pipeline's scheduling and traceability requirements.

We evaluate the setup workload of a single employee. The endpoint is the start of culture for each batch. The resulting timestamp anchors a separate timetable for a collection worker. This distinction allows the same setup workload to be compared across allocations even when the cultures mature on different days.

The same schedule raises a secondary, energy-facing question: how does a scheduling decision re-distribute the laboratory's attributed electricity across time-of-use price bands? We answer it by pricing the setup window under four city tariff structures, presenting the outcome as a demand-side time-of-use allocation rather than an energy-efficiency claim.

\section{Materials and methods}

\subsection{From SOP text to operator work orders}

\begin{figure}[t]
\centering
\includegraphics[width=\linewidth]{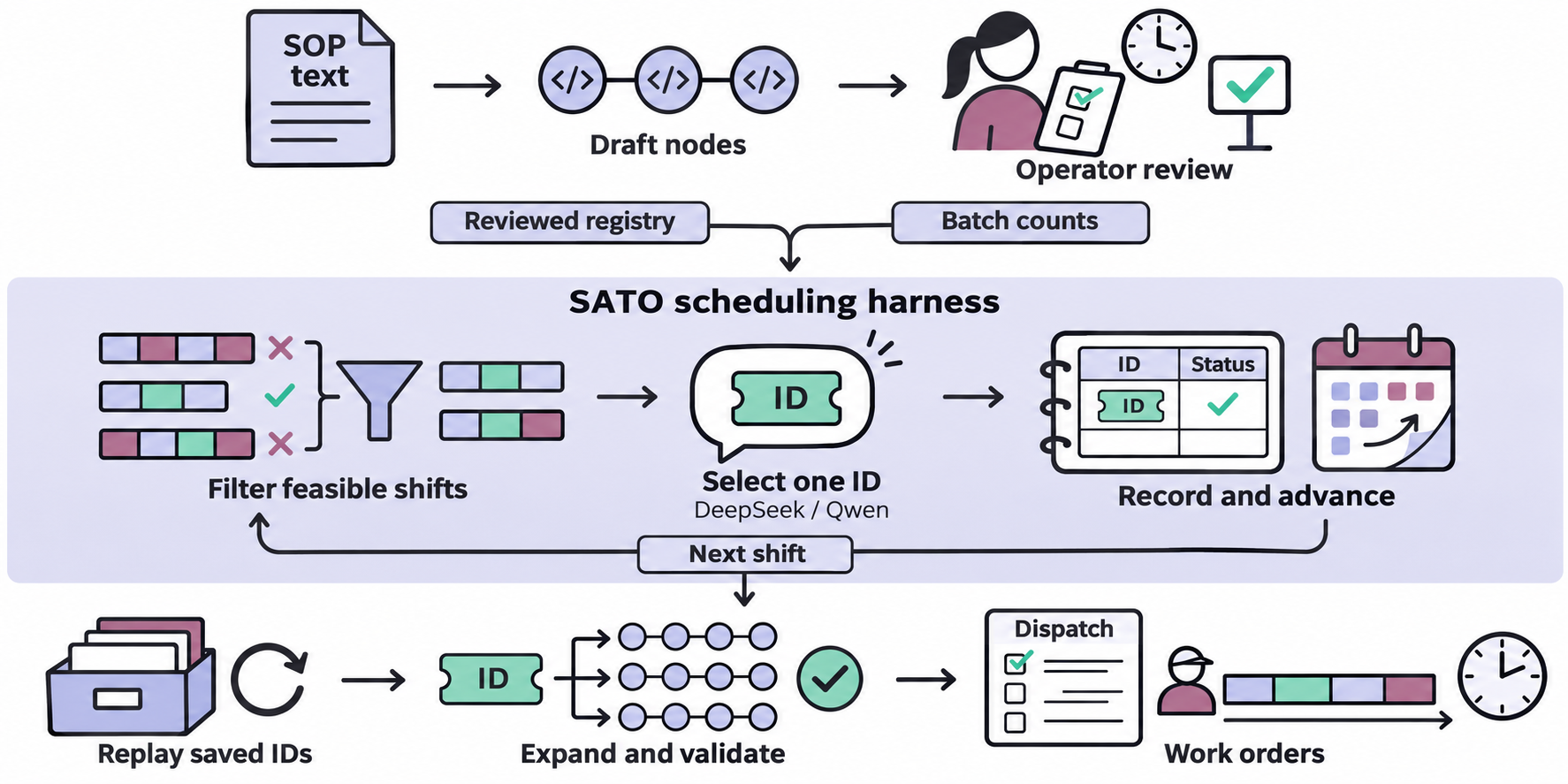}
\caption{From SOP text to reproducible work orders through the SATO scheduling harness. The upper row shows how source instructions can be prepared for operator review. Within the harness, each shift selection updates the remaining workload and any batch due to resume. Recorded selections can be replayed offline through the same scheduling checks. The resulting node-level table supplies the work orders and Gantt chart. Batch completion times anchor a separate collection timetable.}
\label{fig:1}
\end{figure}

Figure~\ref{fig:1} distinguishes SOP preparation from the scheduling harness evaluated in this study. During preparation, an LLM can draft actions, typed ports and links from SOP text. An operator reviews the nodes and supplies timing estimates and permissible overnight checkpoints. The harness takes the reviewed node registry and requested batch counts as input. For each shift, the host enumerates patterns that satisfy the current constraints and admit a feasible continuation through the end of the week. The model selects one offered pattern ID. The host records the choice and carries unfinished batches into the next shift. After the last selection, it expands the plan into batch-specific node executions and validates the complete schedule.

A node defines an action and names the material types it accepts and produces. In an SOP graph, each occurrence of a node records its source instruction, material group and timing parameters. An output can feed an input of a compatible type. The batch run, producing task, output port and item number together identify the particular material to collect. Separate links record steps that must occur in sequence even when no material passes between them.

Each work-order entry identifies its batch, scheduled interval and source unit. A joint assignment retains an execution identifier for each contributing batch, allowing the batches to follow separate downstream instructions. The final setup entry records culture start and initiates the collection clock.

\subsection{Case data, scheduling rules and reference allocation}

We designated the three base SOPs A, B and C. For each, we extracted setup from the reviewed v1.0 workflow from the first preparation task through culture start. A ends when the inoculated plates enter the incubator (source tasks 1001--1008). B ends when that day's five inoculated treatment groups enter the incubator (6001--6006). C ends when the operator records the start of fermentation after vessel preparation and equipment startup (3001--3010). We retained zero-duration positions, counted nodes by their registered duration and tallied positions with external inputs, links from earlier setup nodes and declared outputs. We calculated overlap using distinct operation classes.

Each setup node reserved a single employee timeline for the greater of its registered labor and equipment times. Hands-on time was tallied separately from that reservation. Each node remained intact. Work could switch to another ready batch between nodes, with an ordinary within-shift pause of at most four hours. In the reference schedule, each setup began and ended within one shift. Preparation and handling of separate samples retained their individual work records. Culture time, harvest and subsequent assays fell outside the setup allocation.

We fixed B at one batch, required both other families to be present and searched for workloads that could finish in five eight-hour weekday shifts with checkpoint decomposition but could not fit if every setup had to remain within one shift. Among these workloads we chose the registered hands-on total closest to 40~h. All batches were available at the start of the week. This deliberate selection tests whether checkpoint decomposition can overcome a whole-batch packing limit.

A dynamic program enumerated feasible shift contents by remaining batch counts. The reference could order whole batches freely. SATO could additionally divide C after node 14 into consecutive segments of 140 and 50~min, with the second segment assigned to the next working shift. All nodes remained intact, and neither allocation merged operations. We checked each batch's node count, execution order and the eight-hour limit. The search returned a feasible five-shift allocation without optimizing Friday's finish time.

Each allocation also produced an event list for the collection worker. Each batch's own culture start anchored a scenario with one collection every 24 elapsed hours, including weekends, within a ten-day reporting window. Collection clocks for A stopped at the 58~h culture endpoint and those for B at the seven-day harvest. C has source records at 5 and 10~d and an unspecified final endpoint. A source milestone coinciding with a daily event appears once with both labels. The output records due times; collection service durations and staffing feasibility were outside this experiment.

\subsection{Electricity and cost estimation}

Both calendars began at 08:00 on the first working Monday of December 2026 (7 December 2026). We attributed electricity use to the window through the last setup completion, including intervening nights, at a continuous inventory load of approximately 21.8~kW (Supplementary Table~S1). This comparison is an accounting attribution of the setup window rather than a measured energy saving: the modeled schedules are energy-only tariffs, with a flat-period rate normalized to CNY 1/kWh and no demand or fixed charges. Each calendar minute contributed its share of energy at the applicable time-of-use rate. Weekend hours were priced at the same weekday rates, which follows directly from the cited documents rather than from a separate assumption (see Supplementary Table~S2). Supplementary Table~S2 gives the rates and clock intervals; Supplementary Table~S3 shows the SATO calculation by tariff band. Costs were evaluated after the schedules were fixed, so no schedule was optimized against the tariffs.

\subsection{Version comparisons and model evaluation}

We retained the reconstructed comparison parents for seven SOP versions and counted the registered positions belonging to setup in each source. The dual-arm version A v1.1 includes setup for both experimental arms (tasks 2001--2007 and 2017--2022). The other derived versions use tasks 4001--4007, 5001--5007 and 7001--7006. These counts describe scope and granularity within a version. The comparisons do not establish historical descent. Figure~4a recounts archived change annotations. For A v1.1, the comparison snapshot contains 173 positions and the timing export contains 177. The four additional positions all belong to task 2010, outside the setup ranges.

All three model configurations received the Figure~3b workload (three A, one B and seven C setups). The harness read the ordered setup nodes and their elapsed and labor times from the reviewed registry. It allowed overnight handover after node 14 of C and required at least one split to exercise that function. The five shifts each required 7--9~h of hands-on work, with at most 9~h elapsed per shift and 40~h of weekly labor. The flexible daily limit differs from the fixed 8~h limit in Figure~3. Collection was assigned separately.

Shanghai Jiao Tong University (SJTU) provided the LLM service for the interface test through its \href{https://aic.sjtu.edu.cn/home?currentMenu=intro}{Zhiyuan No.\ 1 (Reaching the Future No.\ 1)} platform. The platform lists DeepSeek V4 Flash in standard mode (\texttt{deepseek-chat}) and reasoning mode (\texttt{deepseek-reasoner}), and Qwen3.8-27B (\texttt{qwen3.8-27b}). We used these endpoint aliases as documented in the \href{https://apps.hpc.sjtu.edu.cn/posts/claw-guide-sjtu-api}{SJTU API guide}.

For each shift the host enumerated patterns and checked remaining demand, outstanding tails and the existence of a feasible continuation. The menu gave the number of new overnight splits, hands-on minutes and elapsed minutes for each candidate. The model chose one pattern. The host assigned batch identifiers, expanded the five choices into individual nodes, verified coverage and order, and generated the Gantt chart from the node table. All three endpoints used the same scheduling instructions and one workload. For Figure~4 we retained one complete live run per endpoint on 3 December 2026 (Shanghai time), with five successive choices in each run. Each request omitted temperature and top\_p, leaving their effective values to the service. Chat and Qwen used a 3,500-token completion limit with no reasoning-effort override. In an earlier development run, Reasoner returned three length-limited responses at the first shift (3,500 completion tokens each). The published Reasoner run used a 16,000-token limit per request and low reasoning effort. The nonstreaming responses recorded API timestamps; for the streamed Reasoner run, the access date comes from the local trace file. The five recorded selections per endpoint are reproduced offline from the release, and the per-response metadata is archived in \texttt{call\_records.csv} (Supplementary Table~S6).

\subsection{Formal statement and the host algorithm}

The weekly allocation is a single-resource (one employee timeline) scheduling problem with precedence and a per-shift elapsed-time limit. A setup job from family A, B or C has a registered duration $d$ (220, 300 and 190~min). Family C carries a reviewed overnight checkpoint that partitions it into a head $H$ (nodes 1--14, 140~min) and a tail $T$ (nodes 15--19, 50~min). A shift is a sequence of whole jobs or C-heads whose total elapsed time does not exceed the shift limit $L$ (480~min in Figure~3, 540~min in Figure~4) and whose hands-on total lies between 420 and 540~min. A C-tail must open the next shift, and every node keeps its order. A week is feasible when every job appears exactly once across at most five shifts.

The host does not optimize; it enumerates and filters. Let $(a, b, c, p)$ be the remaining whole A, B and C counts and the number of outstanding C-tails. A pattern $(x, y, z, q)$ with $x$ whole A, $y$ whole B, $z$ whole C and $q$ new C-heads is admissible when its elapsed time $t = 220x + 300y + 190z + 140q + 50p$ satisfies $0 < t \leq L$~and $z + q \leq c$, and the successor state $(a - x, b - y, c - z - q, q)$ admits a feasible continuation within the remaining days. The dynamic program decides the latter; the model sees only the admissible menu for the current shift and returns one pattern ID.

\begin{algorithm}[h]
\caption{Feasible continuation check}
\label{alg:feasible}
\begin{algorithmic}[1]
\Function{Feasible}{$a, b, c, p, days, split$}
  \If{$a + b + c + p = 0$}
    \State \Return $()$
  \EndIf
  \If{$days = 0$ \textbf{or} $220a + 300b + 190c + 50p > L \cdot days$}
    \State \Return None
  \EndIf
  \For{each admissible pattern $(x, y, z, q)$ in decreasing $t$}
    \State $tail \gets \Call{Feasible}{a - x, b - y, c - z - q, q, days - 1, split}$
    \If{$tail \neq$ None}
      \State \Return $((p, x, y, z, q, t),) + tail$
    \EndIf
  \EndFor
  \State \Return None
\EndFunction
\end{algorithmic}
\end{algorithm}

Because every offered pattern already admits a feasible completion, any legal selection yields a valid five-shift schedule; the language model contributes a preference over equally feasible allocations rather than feasibility itself (Section~3.5).

\section{Results and discussion}

\subsection{Structure and duration of setup}

\begin{figure}[t]
\centering
\includegraphics[width=\linewidth]{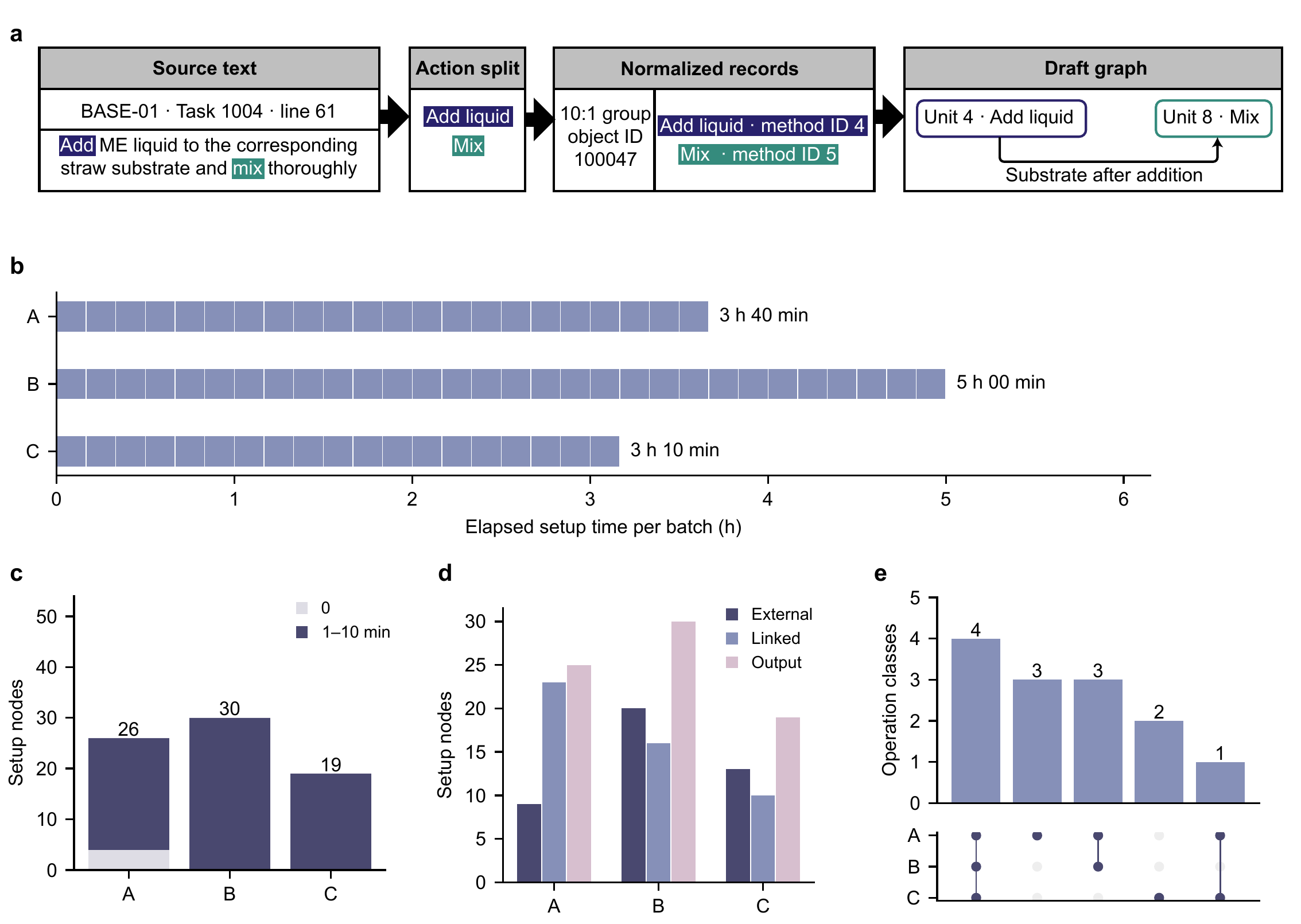}
\caption{From source text to setup assignments. (a) Example of SOP decomposition. (b) Per-batch elapsed setup time on one employee timeline. Thin boundaries mark individual positive-duration nodes. (c) Number of setup positions by registered duration. (d) Positions with an external input, a linked setup input or a declared output. Categories can overlap. (e) Exclusive intersections of setup operation classes. Dots indicate the participating base workflows.}
\label{fig:2}
\end{figure}

The three base workflows contained 75 setup positions (Figure~\ref{fig:2}). A occupied 220~min across 26 positions, B occupied 300~min across 30, and C occupied 190~min across 19. Their registered hands-on times were 210, 300 and 190~min, respectively. A included zero-duration records for transfer into the incubator and commencement of timing. Four operation classes appeared in all three workflows. Individual definitions still carried the object and material links for their own batch.

\subsection{Weekly setup allocation and handover}

The selected workload contained three A batches, one B batch and seven C batches. B requires five hours and leaves only three hours in its shift. The shortest whole setup, C, requires 3~h~10~min, so B occupies a shift alone. At most two whole batches fit in any other shift. The ten remaining batches therefore require at least five further shifts. Figure~3a attains this six-shift lower bound.

In Figure~3b, C2 and C3 reach their approved pause point on Monday and finish on Tuesday. On Thursday the operator uses 2~h~20~min after B1 to start C6, completing its remaining 50~min on Friday. These three overnight pauses preserve all 241 source instances. Both allocations reserve 38~h~10~min, including 37~h~40~min of hands-on labor (Table~\ref{tab:1}). The collection clock starts after the final segment of each setup.

\begin{table}[t]
\centering
\caption{Fixed workload with whole-batch and checkpoint-based allocation.}
\label{tab:1}
\begin{tabular}{lcc}
\toprule
Metric & Whole-batch reference & SATO\\
\midrule
Completed setups (A / B / C) & 3 / 1 / 7 & 3 / 1 / 7\\
Source execution instances & 241 & 241\\
Reserved setup time & 38~h~10~min & 38~h~10~min\\
Registered hands-on labor & 37~h~40~min & 37~h~40~min\\
Working shifts used & 6 & 5\\
Last culture start & Following Monday 13:00 & Friday 15:40\\
Calendar window & 173~h & 103~h~40~min\\
\bottomrule
\end{tabular}
\end{table}

\begin{figure}[t]
\centering
\includegraphics[width=\linewidth]{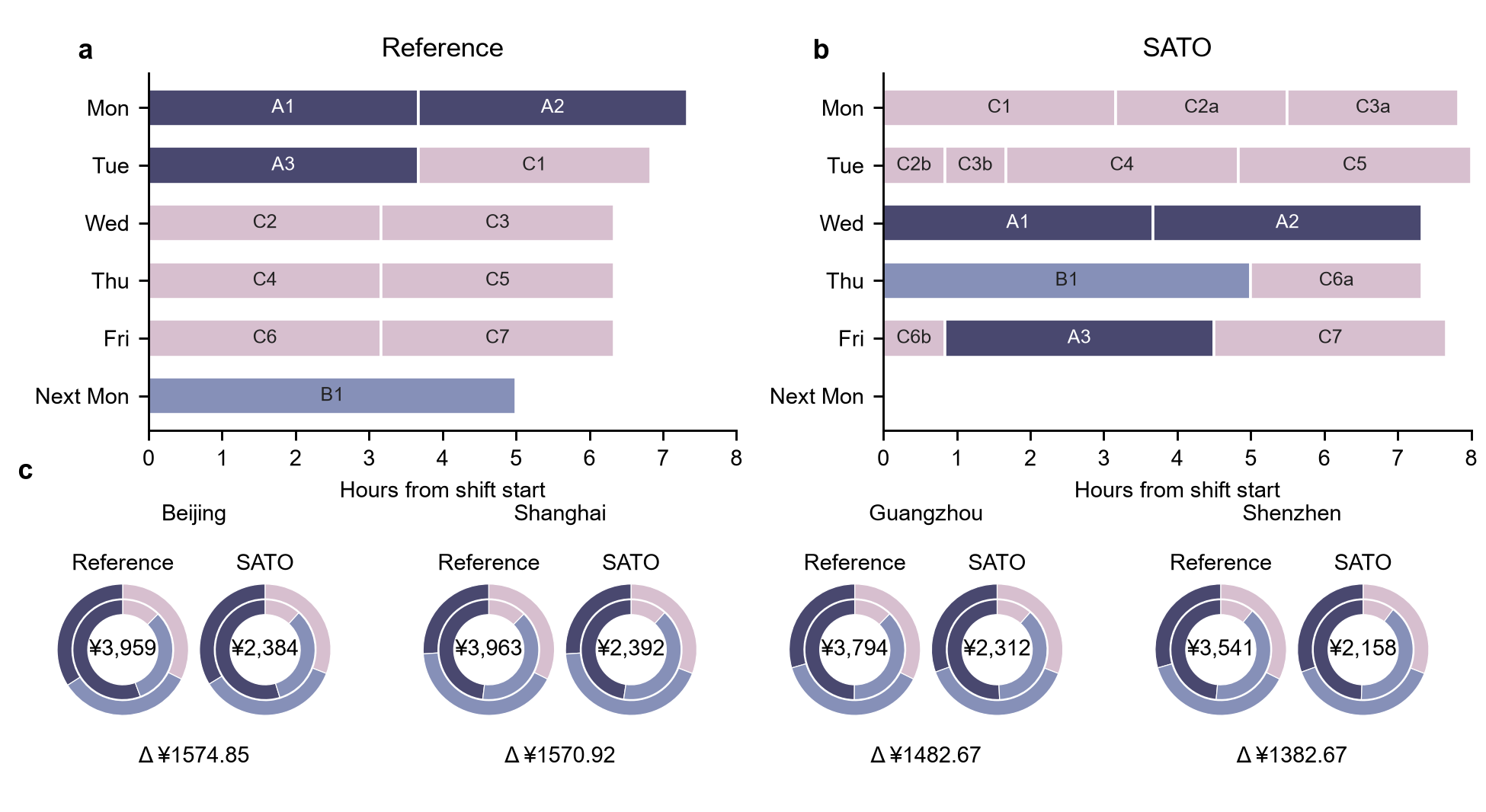}
\caption{Setup schedules and estimated electricity costs for the same eleven batches. In the two schedules, each row is one working shift and the horizontal axis gives hours since 08:00. Bar labels identify individual batches: the letter identifies the SOP and the number identifies the batch within that SOP (e.g., C2 is the second batch of C). (a) In the reference schedule each bar is a complete, uninterrupted setup. The sixth shift falls on the following Monday. (b) SATO allows an overnight pause after node 14 of C. For example, C2a covers nodes 1--14 on Monday and C2b covers nodes 15--19 of the same batch on Tuesday. C3 and C6 use the same convention. All eleven setups finish by Friday. Each node is executed separately in both schedules. (c) Each city has two rings side by side: reference on the left and SATO on the right. For each allocation, the outer band gives the share of electricity use and the inner band the share of cost in peak (dark violet), flat (blue) and valley (pale rose) periods. Centers give estimated total cost in CNY, rounded to the nearest yuan. $\Delta$ below each pair is reference cost minus SATO cost, calculated before rounding.}
\label{fig:3}
\end{figure}

\subsection{Electricity costs over the allocation window}

Both allocations start at 08:00 on Monday. SATO finishes at 15:40 on Friday, while the whole-batch reference needs a sixth shift and finishes at 13:00 the following Monday. The 69~h~20~min difference includes the intervening weekend. At the assumed continuous inventory load, attributed electricity was 3,772.83~kWh for the reference and 2,260.79~kWh for SATO.

Reference and SATO costs were respectively CNY 3,958.63 and 2,383.79 in Beijing, 3,962.56 and 2,391.64 in Shanghai, 3,794.20 and 2,311.53 in Guangzhou, and 3,540.89 and 2,158.22 in Shenzhen. These scenario estimates price the setup allocation window. Site-level savings would require evidence that actual loads change when the last setup finishes.

Because the continuous-load assumption holds the hourly load fixed, the 39.0--39.8\% difference is a pure time-of-use effect: it prices the same 21.81~kW load in different bands, not any change in the load itself. The reference window extends 69~h~20~min beyond the SATO window through a weekend, and those additional hours are priced at the same peak, flat and valley rates as weekdays (Supplementary Table~S2). The comparison therefore implements a demand-side, schedule-driven load-shaping calculation---moving a fixed load across priced bands---rather than a conservation claim.

The 39.0--39.8\% saving is insensitive to the assumed load composition. Because both windows are priced against the same constant load, the load cancels in the ratio: retaining only the genuinely continuous instruments (two refrigerators, the ultra-low-temperature freezer and the fermenter, 7.90~kW instead of 21.81~kW) leaves each city's percentage unchanged and scales the absolute amounts, for example to CNY 1,433.69 and 863.33 in Beijing (Supplementary Table~S4). The percentage therefore does not depend on which instruments are assumed continuous; the absolute attribution does.

\subsection{SOP revision history and model-assisted shift selection}

\begin{figure}[t]
\centering
\includegraphics[width=\linewidth]{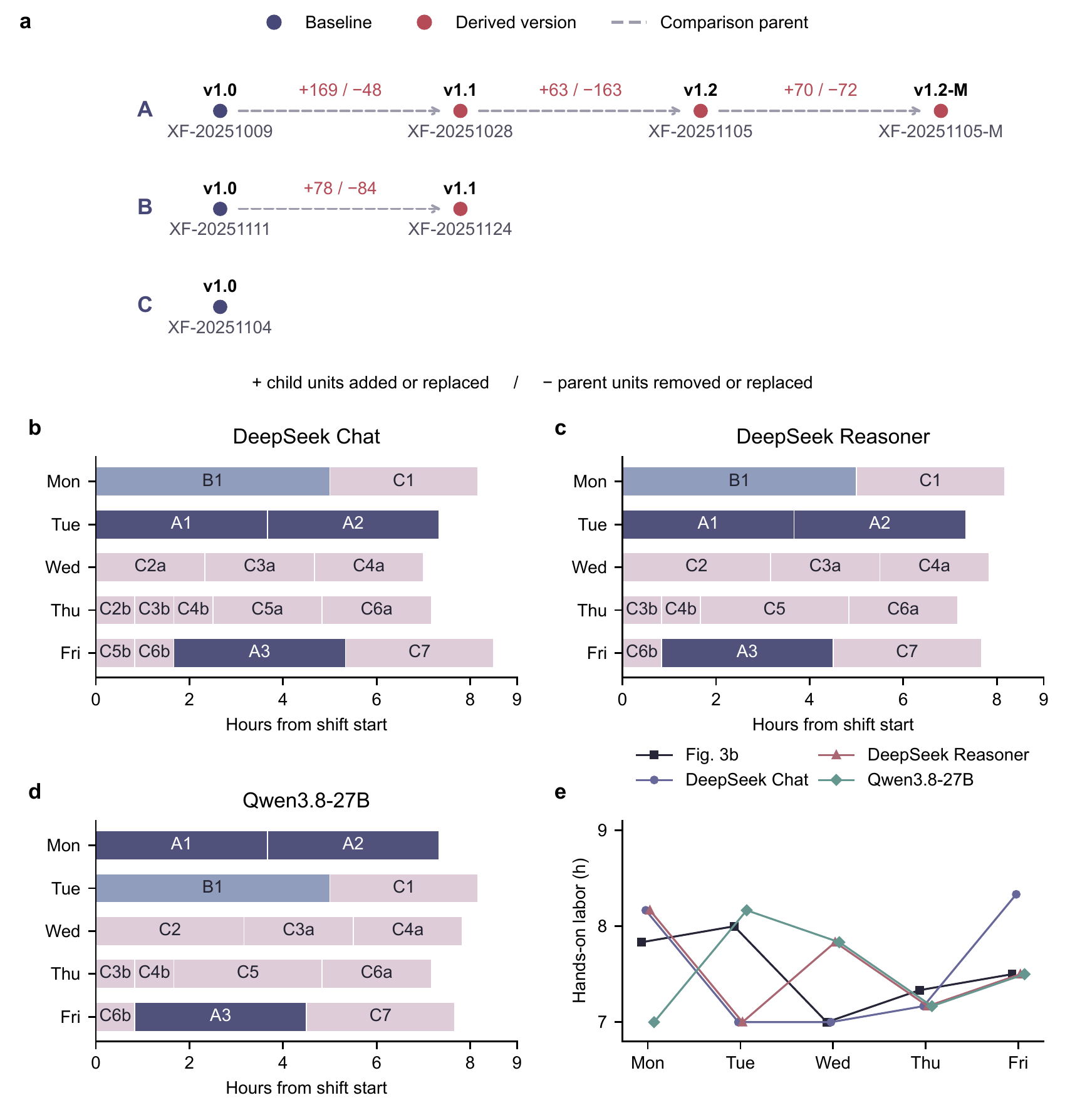}
\caption{SOP version history and schedules generated with the SATO harness. (a) Arrows link each SOP version to its comparison parent. Red numbers count child units added or replaced ($+$) and parent units removed or replaced ($-$). (b--d) Five-shift schedules for the same eleven batches, selected by DeepSeek Chat (b), DeepSeek Reasoner (c) and Qwen3.8-27B (d). Each bar shows an uninterrupted sequence of setup nodes. Letters A--C denote SOP families and numbers identify individual batches. For example, C2a and C2b denote nodes 1--14 and 15--19 of batch C2 on successive working days. (e) Daily hands-on labor calculated from the assigned nodes. The Figure 3b schedule allowed up to 8 elapsed hours per shift and the three model-assisted schedules allowed up to 9.}
\label{fig:4}
\end{figure}

Across the seven versions, the registered setup counts were 26, 56, 26 and 25 for versions of A, 30 and 32 for versions of B, and 19 in C (Figure~\ref{fig:4}). The largest count belonged to the dual-arm procedure. Its two preparations illustrate why a version label and a documented setup boundary matter when the same family name is used for different amounts of work.

Each of the three recorded runs scheduled the eleven requested batches in five shifts. Across the five responses, Chat used 35 completion tokens, Qwen used 37 and Reasoner used 9,601, including 9,523 reported reasoning tokens. All 15 responses ended with the stop status (Supplementary Table~S6). Each schedule accounted for the same 241 node instances and 37~h~40~min of hands-on labor as Figure~3b. The allocations differed in where the worker stopped overnight. DeepSeek Chat split five batches, while DeepSeek Reasoner, Qwen and the Figure~3b schedule each split three. Reasoner and Qwen exchanged their Monday and Tuesday assignments and selected identical patterns from Wednesday onward (Figure~4c,d). Peak daily labor was 8~h~20~min for Chat, 8~h~10~min for Reasoner and Qwen, and 8~h for Figure~3b (Figure~4e). Offline replay of the five recorded selections per endpoint reconstructed each node-level schedule from the reviewed registry and passed the coverage, shift-length and weekly labor checks~\cite{guo2026}.

\subsection{Discussion}

Kourani et al.~\cite{kourani2024} generated process models from text, and Li et al.~\cite{li2026} compiled laboratory protocols into coordinated human and machine workflows. For operator scheduling, a further decision is which source event ends one worker's assignment and starts the next worker's clock. In this case, incubator transfer or the recorded start of fermentation gives a reproducible handover. A five-group batch can have several material identifiers and one culture-start timestamp.

With the same employee and workload, the benefit of decomposition depends on whether a batch fits in the unused part of a shift. B1 leaves three hours on Thursday. An entire C batch exceeds that space by ten minutes, while its approved first segment fits with forty minutes to spare. The effect requires neither faster work nor a batching discount.

The one-shift improvement is one-sided under timing uncertainty. Enlarging C's registered 190~min by ten minutes ($+5.3\%$) makes the checkpoint-based five-shift plan infeasible, because the enlarged head no longer fits the three-hour gap after B1 while the extra tails crowd the following mornings; a $+15\%$ error on B has the same effect. Shrinking C never flips the result, because the whole-batch reference still cannot pack seven C setups plus three A and one B into five shifts (Supplementary Table~S5). The conclusion is therefore robust to overestimated durations but fragile to a ten-minute underestimate of C.

A separate sensitivity analysis held the shift assignments in Figure~3b fixed and allowed matching ingredient weighings from identical C recipes to share an appointment (Supplementary Figure~S1a). We modeled the time for $n$ identical weighings of duration $t$ as $n \times t \times 0.9^{(n-1)}$---an assumed 10\% saving per additional batch with no empirical basis---retaining a material identifier for each batch. Pairing reduced hands-on time by 20~min over the week (Supplementary Figure~S1b). Allowing three batches per appointment increased the saving to 38.5~min: five three-batch weighings on Monday saved 28.5~min, and five pairs on Tuesday saved another 10~min. The released time fell early in the week. With the remaining assignments fixed, the last setup still finished on Friday at 15:40, so the electricity attribution in Figure~3c was unchanged. Timing joint weighing, portioning and labeling would establish whether the assumed discount holds in practice.

The electricity result follows from the same endpoint, and it admits two distinct readings. The first is accounting: the whole-batch reference carries its window across the weekend even though no setup work occurs on Saturday or Sunday, so the city tariffs price a weekend of attributed load that SATO avoids; under the continuous-load assumption of Section~2.3 this is a window attribution, not a measured energy saving. The second reading is demand-side. Demand-side management separates load shaping---moving a fixed load across time---from energy conservation---reducing the load itself~\cite{strbac2008,palensky2011,siano2014}. Figure~3c implements the former: time-of-use prices signal that the grid has spare capacity in valley hours, and the SATO schedule shortens the interval over which the setup's load is attributed, shifting the same hourly load away from the extra weekend peak and flat hours that the reference window prices. The result is therefore a reproducible, schedule-driven load-shaping calculation, not a conservation claim. If the loads that actually follow the setup were switched off after completion, the shorter window would also correspond to a real load reduction, but that conditional reading has not been verified in the laboratory: several instruments in Table~S1 (refrigerators, freezers, the fermenter) are continuous loads that keep drawing power regardless of the setup. Instrument-grade load data for one real week is therefore a necessary next step before any energy-efficiency claim, and no demand, load-factor or carbon effect is assessed here.

This eleven-batch mix was selected to expose a packing constraint. The one-shift improvement establishes that an approved pause can matter for this workload. An average effect would require a representative distribution of batch requests. Timing estimates and overnight labels also require independent verification. Collection due times can coincide, and collection staffing was outside the comparison.

The harness assigns different decisions to the scheduler and the language model. Before offering a shift pattern, the scheduler checks that the remaining batches can still fit in the remaining shifts. The model chooses among those patterns, and the scheduler expands its choice into ordered, batch-specific work orders. These runs demonstrate that two model families could use the same interface. The unequal completion limits, endpoint-specific reasoning settings and single retained schedule per endpoint preclude a comparison of model performance or run-to-run reliability. The five choices within a run are dependent observations because each choice changes the next menu. Recording the selected pattern at each shift also makes each published schedule reproducible when an API changes or a new run chooses a different allocation. The released example covers one workload and one reviewed overnight checkpoint~\cite{guo2026}.

Deterministic selection rules reproduce the host's guarantee. Replaying the same shift menus with three non-model policies---first admissible option, earliest finish (largest elapsed time) and fewest splits---each produced a valid five-shift schedule, and 50 random selections all completed the week. The earliest-finish rule used two overnight splits, fewer than the three used by Reasoner, Qwen and the Figure~3b schedule and the five used by Chat, but it achieved those few splits at the cost of balance: its Monday load peaked at 520~min, above the 490--500~min of the model-selected schedules. A single-objective rule optimizes one criterion and pays on the others, whereas the model weighs several stated preferences at once---here, fewer splits and balanced days---without an explicit weighting scheme. The host therefore carries feasibility, and the model contributes a preference over equally feasible allocations. The model's value is in making that preference interface designed to remain portable: the same generic endpoints adapted to the scheduling instructions with no retraining, and, by construction, moving to a new laboratory or SOP collection changes only the reviewed registry and the prompt, not the harness or a hand-written rule set. This division is deliberate, because it keeps recorded selections reproducible after an API changes. It also means the model's added value is limited to choice quality, which was not benchmarked beyond these single runs.

The case study used one SSF collection and operator-entered timing estimates. Independent timing measurements and testing on another SOP collection would establish how well these scheduling rules transfer to a new setting.

\subsection{Terminology and count hierarchy}

The paper uses a consistent vocabulary throughout; the glossary and count hierarchy below make the relationship among the terms explicit.

\begin{itemize}
\item \textbf{SOP}: a prose source of instructions for one procedure family (A, B or C).
\item \textbf{Source task}: a numbered instruction within an SOP version (e.g., tasks 1001--1008 delimit A's setup).
\item \textbf{Node (unit)}: a reviewed action with object, method, typed input/output ports and timing, identified by a unit identifier in the registry.
\item \textbf{Setup position}: one occurrence of a node within a setup scope, counted once per node in the reviewed registry. The three base workflows contain 75 setup positions (26 in A, 30 in B, 19 in C).
\item \textbf{Node instance (execution instance)}: one scheduled execution of a position for a specific batch. The eleven-batch plan (3 A, 1 B, 7 C) schedules 241 instances: $26\times3 + 30\times1 + 19\times7 = 241$.
\item \textbf{Registered position}: a position present in a given version's registry, used in the version comparison (Section~3.4).
\end{itemize}

The hierarchy is \emph{source task $\to$ node / position $\to$ node instance}, with the 75 positions expanded to 241 instances by the requested batch mix.

\section{Conclusions}

SATO provides a scheduling harness through which general-purpose language models can turn reviewed SOP nodes into traceable, batch-specific work orders for a single worker's setup phase. On the eleven-batch setup workload, DeepSeek and Qwen each produced a complete five-shift allocation, and any admissible selection---including deterministic rules---completes the week, so the harness rather than the model carries feasibility. The harness preserved the node order and weekly labor requirement across different daily assignments. The electricity comparison contributes a reproducible demand-side calculation: it maps a scheduling decision to a time-of-use cost and peak--valley allocation across four city tariffs, as an accounting attribution of the setup window rather than a measured energy saving. The versioned software release includes the reviewed registry, model selections, offline replay tests and figure-generation code, allowing readers to reconstruct the work orders and Gantt charts without access to the original model endpoints~\cite{guo2026}. These results are specific to one deliberately selected batch mix in one solid-state fermentation laboratory, with operator-entered timing estimates; generalizing to representative workloads and other SOP collections requires independent timing measurements.

\section*{Code and data availability}

The SATO release~\cite{guo2026} includes the reviewed timing registry, graph metadata, version annotations, electricity assumptions, recorded model choices and scripts for rebuilding the quantitative panels. The offline build checks 14 output tables against archived results. Figure~1 is a schematic. The source-to-node example in Figure~2a was edited by hand, and the release verifies its task, object, method and node identifiers and the link between the two nodes. A separate executable example illustrates clause splitting and reference resolution in a packaging instruction. The scheduling prompt (\texttt{benchmark/setup\_harness/AGENT.md}), the upstream extraction-prompt example (\texttt{benchmark/setup\_harness/SOP\_TO\_NODE.md}) and the shift-menu encoding in \texttt{benchmark/setup\_harness/run.py} are included in the release. The original LLM extraction and the assignment of historical version-change flags have no replayable traces.

\section*{Acknowledgments}

We thank members of the Lu laboratory for helpful discussions. This work was supported by the project ``Reconstruction and Efficient Application of Maize Lipid Synthesis Modules Based on Zero-Carbon-Loss Enzyme Cascade Reactions'' (grant No.\ AF1500150) and by a cooperative project fund with the Shanghai Municipal Agricultural and Rural Committee (grant No.\ GK1500281).

\section*{Author contributions}

Yanfei Zhang and Tong Zhu contributed equally to this work. Y.Z.\ and T.Z.\ jointly designed the study, developed the SATO workflow, curated the SOP data, implemented the case study, analyzed the scheduling results, and drafted the manuscript. C.L.\ and Z.L.\ contributed to SOP process organization, workflow development, and experimental case study validation. J.S.\ and Y.L.\ contributed to research supervision, methodological design, and manuscript revision. Z.-H.G.\ was responsible for software development and implementation of the SATO scheduling harness. All authors reviewed and approved the final manuscript.

\clearpage

\section*{Supplementary material}

\subsection*{Equipment power assumptions}

\begin{table}[h]
\centering
\caption*{\textbf{Supplementary Table S1.} Equipment inventory and power assumptions used in Figure~3c. The calculation assumes one of each listed instrument. The last column gives the load assigned to each instrument throughout the allocation window.}
\begin{tabular}{lcc}
\toprule
Equipment & Inventory rating & Assumed load (kW)\\
\midrule
Dumas nitrogen analyzer & 1.6~kW & 1.6\\
Autoclave & 2.0~kW & 2.0\\
Vacuum drying oven & 1,400~W total, including heater & 1.4\\
Temperature and humidity chamber & 2,200~W & 2.2\\
Four-door refrigerator & 5.43~kWh per 24~h & 0.226\\
Six-door refrigerator & 472~W & 0.472\\
1~L glass fermenter & 1--6~kW & 6.0\\
Clean bench & 500~W & 0.5\\
Forced-air drying oven & 2,200~W & 2.2\\
Analytical balance & 20~W & 0.020\\
Precision balance & 20~W & 0.020\\
Shaking incubator & 2,200~W & 2.2\\
Ultra-low-temperature freezer & 1,200~W & 1.2\\
Vacuum pump & 370~W & 0.370\\
Heated blender & 900~W heater, 500~W motor & 1.4\\
\midrule
\textbf{Total} & & $\approx$21.8\\
\bottomrule
\end{tabular}
\end{table}

The four-door refrigerator contributed its daily energy rating divided by 24~h. The scenario used the upper rating for the fermenter and assumed simultaneous heater and motor operation for the blender. Calculations used the unrounded inventory values.

\subsection*{Time-of-use tariffs and SATO electricity costs}

\begin{table}[h]
\centering
\caption*{\textbf{Supplementary Table S2.} Modeled December time-of-use energy rates in CNY per kWh at a normalized flat rate of 1.0000. Clock intervals use local time and exclude the end time. Beijing uses the peak--valley price ratios published for two-part industrial customers in document Jing Fa Gai Gui [2023] No.\ 11; Shanghai uses those in Hu Fa Gai Jia Guan [2022] No.\ 50; Guangzhou uses the provincial ratios in Yue Fa Gai Jia Ge [2021] No.\ 331; and Shenzhen uses the 10~kV high-supply/high-metering ratios for large industrial and commercial users (101--3,000~kVA). Only the energy-rate component is modeled; demand charges, taxes and other bill components are outside the calculation. The cited documents divide every day into the same peak, flat and valley periods with no weekend or holiday variation, so weekend hours are priced at the same weekday rates.}
\begin{tabular}{lllc}
\toprule
City & Band & Local hours & CNY/kWh\\
\midrule
Beijing & Sharp peak & 18:00--21:00 & 1.9200\\
Beijing & Peak & 10:00--13:00, 17:00--18:00, 21:00--22:00 & 1.6000\\
Beijing & Flat & 07:00--10:00, 13:00--17:00, 22:00--23:00 & 1.0000\\
Beijing & Valley & 00:00--07:00, 23:00--24:00 & 0.4000\\
Shanghai & Sharp peak & 19:00--21:00 & 2.2500\\
Shanghai & Peak & 08:00--11:00, 18:00--19:00 & 1.8000\\
Shanghai & Flat & 06:00--08:00, 11:00--18:00, 21:00--22:00 & 1.0000\\
Shanghai & Valley & 00:00--06:00, 22:00--24:00 & 0.4000\\
Guangzhou & Peak & 10:00--12:00, 14:00--19:00 & 1.7000\\
Guangzhou & Flat & 08:00--10:00, 12:00--14:00, 19:00--24:00 & 1.0000\\
Guangzhou & Valley & 00:00--08:00 & 0.3800\\
Shenzhen & Peak & 10:00--12:00, 14:00--19:00 & 1.5445\\
Shenzhen & Flat & 08:00--10:00, 12:00--14:00, 19:00--24:00 & 1.0000\\
Shenzhen & Valley & 00:00--08:00 & 0.3142\\
\bottomrule
\end{tabular}
\end{table}

Sources for the modeled rates and periods are four public tariff documents, accessed December 2026: Jing Fa Gai Gui [2023] No.\ 11, Notice of the Beijing Municipal Development and Reform Commission on Further Improving the City's Time-of-Use Electricity Pricing Mechanism and Related Matters (\href{https://www.beijing.gov.cn/zhengce/zhengcefagui/202308/t20230822_3227443.html}{Beijing notice}); Hu Fa Gai Jia Guan [2022] No.\ 50, Notice on Further Improving the Municipality's Time-of-Use Electricity Pricing Mechanism (\href{https://www.shanghai.gov.cn/gwk/search/content/e2652e3ab7ee49438d6e82af8880b160}{Shanghai notice}); Yue Fa Gai Jia Ge [2021] No.\ 331, Notice of the Guangdong Provincial Development and Reform Commission on Issues Concerning the Further Improvement of the Province's Peak--Valley Time-of-Use Electricity Pricing Policy (\href{https://www.jiangmen.gov.cn/attachment/0/198/198774/2444829.pdf}{Guangdong notice for Guangzhou}); and the Shenzhen peak--valley price-ratio table for industrial and commercial electricity, published on the Shenzhen Municipal Development and Reform Commission website (\href{https://fgw.sz.gov.cn/attachment/1/1460/1460239/11394935.pdf}{Shenzhen tariff ratios}). The modeled month is December 2026. These documents divide every day into the same periods with no weekend or holiday variation, so weekend hours are priced at the same weekday rates, and only the energy-rate component is modeled (demand, taxes and other bill components are outside the calculation). These normalized rates describe the Figure~3 scenario.

\begin{table}[h]
\centering
\caption*{\textbf{Supplementary Table S3.} Electricity attributed to the SATO allocation from Monday 08:00 to Friday 15:40. Each of the 15 instruments in Table~S1 is assumed continuously energized throughout every listed interval. Their combined load is 21.80825~kW. For each band, energy (kWh) equals load (kW) times elapsed minutes divided by 60. Cost equals energy times the band rate in Table~S2. Sharp-peak energy and cost enter the peak ring segment in Figure~3c. Totals use unrounded values.}
\begin{tabular}{lllccccc}
\toprule
City & Band & Time (h:mm) & Load (kW) & Energy (kWh) & CNY/kWh & Cost (CNY)\\
\midrule
Beijing & Sharp peak & 12:00 & 21.80825 & 261.699 & 1.9200 & 502.46\\
Beijing & Peak & 23:00 & 21.80825 & 501.590 & 1.6000 & 802.54\\
Beijing & Flat & 36:40 & 21.80825 & 799.636 & 1.0000 & 799.64\\
Beijing & Valley & 32:00 & 21.80825 & 697.864 & 0.4000 & 279.15\\
\textbf{Beijing} & \textbf{Total} & \textbf{103:40} & & \textbf{2,260.789} & & \textbf{2,383.79}\\
Shanghai & Sharp peak & 8:00 & 21.80825 & 174.466 & 2.2500 & 392.55\\
Shanghai & Peak & 19:00 & 21.80825 & 414.357 & 1.8000 & 745.84\\
Shanghai & Flat & 44:40 & 21.80825 & 974.102 & 1.0000 & 974.10\\
Shanghai & Valley & 32:00 & 21.80825 & 697.864 & 0.4000 & 279.15\\
\textbf{Shanghai} & \textbf{Total} & \textbf{103:40} & & \textbf{2,260.789} & & \textbf{2,391.64}\\
Guangzhou & Peak & 31:40 & 21.80825 & 690.595 & 1.7000 & 1,174.01\\
Guangzhou & Flat & 40:00 & 21.80825 & 872.330 & 1.0000 & 872.33\\
Guangzhou & Valley & 32:00 & 21.80825 & 697.864 & 0.3800 & 265.19\\
\textbf{Guangzhou} & \textbf{Total} & \textbf{103:40} & & \textbf{2,260.789} & & \textbf{2,311.53}\\
Shenzhen & Peak & 31:40 & 21.80825 & 690.595 & 1.5445 & 1,066.62\\
Shenzhen & Flat & 40:00 & 21.80825 & 872.330 & 1.0000 & 872.33\\
Shenzhen & Valley & 32:00 & 21.80825 & 697.864 & 0.3142 & 219.27\\
\textbf{Shenzhen} & \textbf{Total} & \textbf{103:40} & & \textbf{2,260.789} & & \textbf{2,158.22}\\
\bottomrule
\end{tabular}
\end{table}

\subsection*{Sensitivity of the electricity attribution to the load composition}

\begin{table}[h]
\centering
\caption*{\textbf{Supplementary Table S4.} Sensitivity of the electricity attribution to the assumed load composition. The saving percentage is identical in every scenario because both windows are priced against the same constant load; only the absolute amounts scale. Percentages are computed before rounding.}
\begin{tabular}{p{5.2cm}cccc}
\toprule
Assumed load subset & Load (kW) & Beijing ref (CNY) & Beijing SATO (CNY) & Saving (\%)\\
\midrule
All 15 instruments (Table S1) & 21.81 & 3,958.63 & 2,383.79 & 39.78\\
Continuous only (two refrigerators, freezer, fermenter) & 7.90 & 1,433.69 & 863.33 & 39.78\\
Continuous plus incubator and chamber & 12.30 & 2,232.38 & 1,344.28 & 39.78\\
Continuous plus thermal equipment & 19.87 & 3,606.48 & 2,171.73 & 39.78\\
\bottomrule
\end{tabular}
\end{table}

The percentages are 39.78\% (Beijing), 39.64\% (Shanghai), 39.08\% (Guangzhou) and 39.05\% (Shenzhen) in every row; the rounded load values follow Table~S1.

\subsection*{Sensitivity of the six-versus-five-shift result to timing error}

\begin{table}[h]
\centering
\caption*{\textbf{Supplementary Table S5.} Sensitivity of the six-versus-five-shift result to timing error. The durations of the binding family C (and of B) were scaled, and the five-shift feasibility of the whole-batch reference and the checkpoint-based SATO plan was re-evaluated with the dynamic program of Section~2.5. ``SATO still wins'' means the checkpoint plan is feasible while the whole-batch plan is not.}
\begin{tabular}{lccc}
\toprule
Perturbation & Whole-batch 5-shift & Checkpoint 5-shift & SATO still wins\\
\midrule
C registered (190 min) & No & Yes & Yes\\
C $-10\%$ (171 min) & No & Yes & Yes\\
C $+5.3\%$ (200 min) & No & No & No\\
B $+15\%$ (345 min) & No & No & No\\
\bottomrule
\end{tabular}
\end{table}

\subsection*{LLM call records for Figure 4}

\begin{table}[h]
\centering
\caption*{\textbf{Supplementary Table S6.} The 15 accepted shift selections behind Figure~4, with access date, completion limit, token usage and termination status. All requests omitted temperature and top\_p; every response was dated 3 December 2026 (Asia/Shanghai) and ended with the stop status. Per-request detail is archived in \texttt{benchmark/setup\_harness/call\_records.csv} in the release. Totals: Chat 35 completion tokens, Qwen 37, Reasoner 9,601 (including 9,523 reported reasoning tokens).}
\begin{tabular}{llccccc}
\toprule
Endpoint & Shift & Pattern & Limit & Effort & Completion & Reasoning\\
\midrule
DeepSeek Chat & 1 & BC & 3,500 & --- & 7 & ---\\
DeepSeek Chat & 2 & AA & 3,500 & --- & 7 & ---\\
DeepSeek Chat & 3 & HHH & 3,500 & --- & 7 & ---\\
DeepSeek Chat & 4 & TTTHH & 3,500 & --- & 7 & ---\\
DeepSeek Chat & 5 & TTAC & 3,500 & --- & 7 & ---\\
DeepSeek Reasoner & 1 & BC & 16,000 & low & 4,844 & 4,817\\
DeepSeek Reasoner & 2 & AA & 16,000 & low & 4,438 & 4,409\\
DeepSeek Reasoner & 3 & CHH & 16,000 & low & 152 & 146\\
DeepSeek Reasoner & 4 & TTCH & 16,000 & low & 148 & 139\\
DeepSeek Reasoner & 5 & TAC & 16,000 & low & 19 & 12\\
Qwen3.8-27B & 1 & AA & 3,500 & --- & 7 & ---\\
Qwen3.8-27B & 2 & BC & 3,500 & --- & 7 & ---\\
Qwen3.8-27B & 3 & CHH & 3,500 & --- & 7 & ---\\
Qwen3.8-27B & 4 & TTCH & 3,500 & --- & 8 & ---\\
Qwen3.8-27B & 5 & TAC & 3,500 & --- & 8 & ---\\
\bottomrule
\end{tabular}
\end{table}

\subsection*{Joint weighing under fixed shift assignments}

\begin{figure}[h]
\centering
\includegraphics[width=\linewidth]{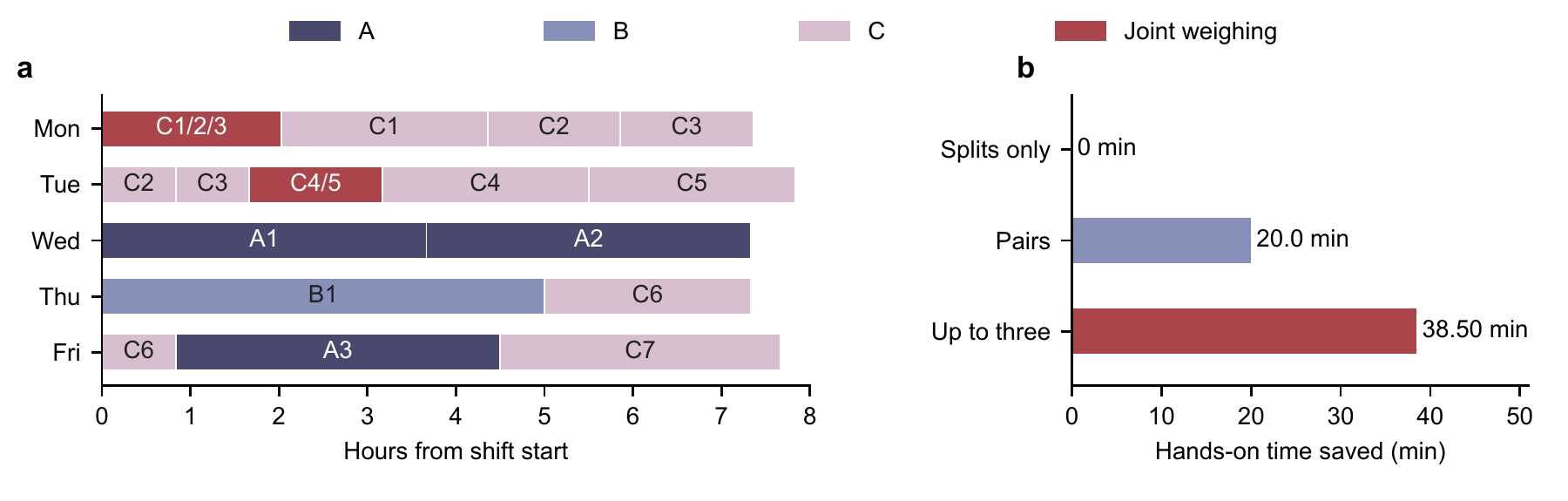}
\caption*{\textbf{Supplementary Figure S1.} Joint weighing with the shift assignments from Figure~3b held fixed. (a) Each row shows one employee shift. Batch identifiers follow Figure~3. Red bars show weighing operations shared across batches: C1/2/3 denotes the five ingredient weighings shared by C1, C2 and C3 on Monday, and C4/5 denotes the corresponding operations shared by C4 and C5 on Tuesday. Each batch then continues under its own identifier. (b) Bars give modeled hands-on minutes saved relative to checkpoint splitting alone. ``Splits only'' allows no joint weighing, ``Pairs'' allows two batches per weighing, and ``Up to three'' allows two or three. The corresponding savings are 0, 20 and 38.5~min.}
\label{fig:S1}
\end{figure}

\end{document}